\pdfoutput=1
\documentclass[final,3p,times,authoryear]{elsarticle}

\usepackage{amsmath,amssymb}
\usepackage{booktabs}
\usepackage{array}
\usepackage{microtype}
\usepackage{tikz}
\usetikzlibrary{arrows.meta,positioning,calc}
\usepackage{hyperref}

\hypersetup{
  colorlinks=true,
  linkcolor=blue,
  citecolor=blue,
  urlcolor=blue,
  pdftitle={Still a Gold Mine: Algorithm-Engineering Case Studies and Open Questions in Computational Statistics},
  pdfauthor={Robin Nunkesser}
}

\makeatletter
\def\ps@pprintTitle{%
  \let\@oddhead\@empty
  \let\@evenhead\@empty
  \let\@oddfoot\@empty
  \let\@evenfoot\@empty
}
\makeatother

\begin{document}
\begin{frontmatter}
  \title{Still a Gold Mine: Algorithm-Engineering Case Studies and Open
  Questions in Computational Statistics}
  \author{Robin Nunkesser}
  \ead{robin.nunkesser@hshl.de}
  \address{Department of Computer Science, Hamm-Lippstadt University
  of Applied Sciences, Marker Allee 76--78, 59063 Hamm, Germany}
\begin{abstract}
  Fifty years ago, Michael Ian Shamos described statistics as a
  ``gold mine'' for applied computational complexity. This perspective
  argues that AI-assisted mathematical reasoning and agentic
  research-software engineering have changed how researchers can explore
  it: they make it practical to connect statistical bottlenecks with
  established algorithmic ideas, identify promising problems, and test
  candidate formulations through prototypes at a breadth and pace that
  would otherwise be difficult to achieve. We present six illustrative
  proof-of-concept studies, all identified and developed with AI
  assistance, spanning generalized medians, streaming $Q_n$ estimation,
  non-negative best-subset regression, Friedman rank-sum distributions,
  Ising-lattice dynamic programming,
  and U-statistic variance estimation. The studies apply established
  algorithmic techniques rather than propose a unified new algorithmic
  framework. On the tested instances, complete combinatorial methods
  can be practical, while floating-point arithmetic, finite-tolerance
  solvers, and exponential state spaces set important limits. A
  provisional exploratory keyword-based screen of the contemporary
  literature suggests further problems that may benefit from
  algorithm-engineering approaches. Eight research targets are presented
  for further investigation, not as confirmed gaps in the state of the
  art. The research workflow builds on the
  AI-assisted research-software and evidence-gating practices described
  in our prior work.
  This paper is a perspective and research agenda, not a systematic
  review or a controlled evaluation of AI's effects. It reports the
  verification scope and benchmark provenance of each case and
  identifies questions for further work.
\end{abstract}

\end{frontmatter}

\section{Introduction: The 50-Year-Old Mine}

Half a century ago, at the dawn of computational geometry, Michael
Ian Shamos \citeyearpar{Shamos1976} offered a programmatic observation on
the relationship between computer science and statistics:

\begin{quote}
  From the viewpoint of applied computational complexity, statistics
  is a gold mine, for it provides a rich and extensive source of unanalyzed
  algorithms and computational procedures.
\end{quote}

In the decades following Shamos's remark, interdisciplinary work
developed landmark exact algorithms for robust scale estimators such as
$Q_n$ and $S_n$ \citep{Rousseeuw1993}, geometric methods for
low-dimensional robust regression \citep{Croux1994,Bernholt2007}, and
computational-geometry algorithms for statistical depth and multivariate
medians \citep{RousseeuwHubert2015}. Yet in everyday statistical
computing, subsampling, sketches, and generic Monte Carlo approximations
often remain the default whenever exact computation appears too costly or
too laborious to engineer. Rather than proposing a new algorithmic
paradigm, this perspective asks whether AI-assisted prospecting can make
it more practical to recognize such statistical bottlenecks, connect
them to established computer science ideas, and test promising
algorithm-engineering approaches.

Fifty years after Shamos, the gold mine has not been exhausted, but the
tools for prospecting have changed. AI-assisted mathematical reasoning
and agentic research-software engineering can lower the effort of
connecting statistical bottlenecks to established algorithmic ideas and
testing candidate formulations in working prototypes
\citep{nunkesser2026airesearch,nunkesser2026evidencegated}. All six
proof-of-concept studies (PoCs) presented here were identified and developed with AI assistance.
They serve as illustrative cases and a basis for research questions,
not as a controlled evaluation of AI's causal effects or as universal
claims about performance and correctness. Human-governed novelty checks,
verification, and reproducible benchmarking remain central.

The remainder of the paper is organized as follows. Section~2 describes
the AI-assisted prospecting workflow. Section~3 presents a working
toolkit of classical algorithmic levers, and Section~4 illustrates how
they connect to six statistical proof-of-concept studies. Section~5
derives an exploratory research agenda, and Section~6 discusses
verification boundaries and reproducibility.

\section{AI-Assisted Prospecting: Linking Problems to Algorithmic Ideas}

Applying established computer science techniques across statistical
subfields has often required substantial manual effort to screen
literature, reformulate problems, and build working prototypes. Furthermore, the required algorithmic ideas can be scattered across computational geometry, discrete optimization, statistical computing, and other fields. 

AI-assisted mathematical reasoning and agentic research-software
engineering can support this prospecting process by connecting
statistical bottlenecks with algorithmic ideas and enabling rapid
prototype evaluation~\citep{zheng-etal-2025-automation}. The
research-software and evidence-gating methodology informing this
workflow is described in our prior work
\citep{nunkesser2026airesearch,nunkesser2026evidencegated}.

In this paper, AI assistance was integral to identifying all six PoCs
and developing their prototypes. The workflow spans cross-disciplinary
literature screening, problem-to-lever mapping, polyglot implementation,
benchmark-driven refinement, and human evidence gates. These stages
describe our research approach; this perspective does not estimate the
causal effect of AI assistance against a non-AI workflow. AI does not
remove complexity barriers or certify novelty and correctness on its
own, so human-governed state-of-the-art checks, verification, and
reproducible benchmarking remain central.

The workflow can be read as six stages. It is iterative rather than
strictly sequential: a candidate that does not pass the early novelty
screen can be dropped or reformulated, while verification can trigger
further implementation and testing.
\begin{enumerate}
  \item \textbf{Bottleneck identification and formalization:} Starting
    from a statistical
    procedure that is commonly approximated or computed naively, AI
    assistance helps to state the underlying computational problem,
    its objective, and the prevailing computational approach (e.g., a
    pairwise statistic, a combinatorial search, or a distribution that
    is usually simulated) independently of its domain-specific
    vocabulary.
  \item \textbf{Problem-to-lever mapping:} The abstracted problem is
    matched against classical algorithmic ideas from other fields, such
    as those collected in Section~3. This cross-disciplinary linking
    step is where AI assistance is most useful to us, because relevant
    techniques are scattered across computational geometry, discrete
    optimization, and statistical computing among other fields. The
    output is one or more candidate reformulations, not a novelty claim.
  \item \textbf{Early human novelty screen:} Before a prototype is
    built, a human reviewer checks the closest prior work and known
    algorithms and decides whether a candidate merits implementation.
    This is a triage step, not proof that the problem or algorithm is
    novel.
  \item \textbf{Prototype implementation:} Candidate reformulations are
    implemented as working prototypes, typically in C with R or Python
    interfaces or benchmark scripts, so that ideas are tested rather
    than only argued. The implementation is guided by the methodology described in our prior work~\citep{nunkesser2026airesearch}.
  \item \textbf{Verification and benchmarking:} Prototypes are checked
    against brute-force or reference implementations on small instances
    and then timed on larger workloads. The verification scope and the
    benchmark protocol are recorded separately.
  \item \textbf{Final evidence gate and claim calibration:} Before a
    result is treated as a finding, a human reviewer revisits the
    novelty screen and checks the correctness evidence, benchmark
    protocol, and scope of the claim. Results that do not pass this
    gate remain candidate leads rather than findings.
\end{enumerate}

\section{The Prospector's Toolkit: Seven Algorithmic Levers}

Seven recurring computer science levers emerge from our literature
exploration. Varying in remaining headroom and scope, they serve as a
working toolkit rather than an exhaustive taxonomy:

\begin{enumerate}
  \item \textbf{Lever A — Geometric Duality and Arrangements:}
    Connecting directly back to Shamos \citeyearpar{Shamos1976},
    geometric duality~\citep{Chazelle1985} can transform suitable
    continuous estimation problems into combinatorial problems on
    arrangements. Applications include low-dimensional robust
    regression, such as least quartile difference
    (LQD; \citealp{Croux1994,Bernholt2007}) and least median of squares
    (LMS; \citealp{Rousseeuw1984}), as well as statistical
    depth~\citep{RousseeuwHubert2015}, where topological
    sweeping~\citep{EdelsbrunnerGuibas1989}, parametric
    search~\citep{Megiddo1981}, and slope-interval methods exploit
    arrangement structure. Our exploratory search did not establish an
    advantage over the state of the art sufficient for a case study
    under this lever; this limited search does not show that its
    opportunities are exhausted.
  \item \textbf{Lever B — Order-Statistic Reformulations, Implicit Matrix
    Searching, and Prefix Sums:} For suitable pairwise and
    $U$-statistic computations, sorted order can reveal structure that
    avoids enumerating or materializing all pairs. Techniques include
    implicit selection in sorted matrices~\citep{JohnsonMizoguchi1978},
    as in $Q_n$~\citep{Rousseeuw1993} and Hodges--Lehmann estimation,
    and prefix-sum sweeps, as in first-order variance estimation for
    Gini's mean difference. Some such problems admit
    $\mathcal{O}(n \log n)$ algorithms; the bound depends on the
    statistic and the structure exploited.
  \item \textbf{Lever C — Discrete Optimization:} Some greedy
    procedures can be replaced by global optimization formulations
    using mixed-integer programming (MIP) and
    branch-and-cut~\citep{PadbergRinaldi1991}, branch-and-bound
    (BnB; \citealp{LandDoig1960}), or SAT and related
    MaxSAT methods~\citep{MarquesSilva1999}.
    An optimality certificate depends on the formulation, the solver's
    termination status, and numerical tolerances; resource-limited runs
    may instead provide a feasible solution and a bound.
    Modern applications include best-subset, non-negative, and sparse
    robust regression~\citep{Bertsimas2016,Pfeiffer2025}, optimal
    decision trees~\citep{BertsimasDunn2017,Tan2026}, and exact
    experimental design.
  \item \textbf{Lever D — Combinatorial Enumeration, Gray Codes, and
    Bit-Parallelism:} Fixed-size subset problems ($\binom{n}{k}$) in
    high-breakdown estimation (e.g., generalized
    medians~\citep{Wilde2013}) and subset selection can exploit
    compact bit representations and efficient enumeration via
    Gosper's hack~\citep{Gosper1972} or combinatorial Gray
    codes~\citep{Knuth2011}. When successive subsets differ in only a
    few elements, suitable kernels admit $\mathcal{O}(1)$ incremental
    updates; a single-register representation requires the subset
    universe to fit the machine word, and because $\binom{n}{k}$ grows
    exponentially when $k/n$ is fixed, practical enumeration depends on
    $(n,k)$ and per-subset cost.
  \item \textbf{Lever E — Exact Null Distributions via Dynamic
    Programming, FFT, and Generating Functions:} For permutation,
    rank-sum, and discrete graphical statistics, dynamic programming,
    fast Fourier transforms~\citep{CooleyTukey1965}, or
    generating functions can compute null distributions without Monte
    Carlo sampling error when the problem structure permits. Such
    methods are useful for exact contingency-table
    tests~\citep{MehtaPatel1983}, rank-sum
    distributions~\citep{Eisinga2017}, permutation tests, and lattice
    models~\citep{MartinDelCampo2017}. They can be especially
    attractive for rare tails, where direct Monte Carlo estimation may
    require many samples. Complete combinatorial computation does not
    by itself guarantee numerically exact probabilities: precision,
    underflow, and computational cost depend on the implementation.
  \item \textbf{Lever F — Structural Invariance and
    Incremental/Streaming Maintenance:} When consecutive inputs overlap
    or differ only locally, algorithms can reuse unchanged intermediate
    results and update maintained state rather than recompute from
    scratch. This principle includes online
    recurrences~\citep{Welford1962} and sliding-window
    methods~\citep{Nunkesser2009,Cafaro2021}; approximate quantile
    sketches~\citep{GreenwaldKhanna2001,Epicoco2022} offer another
    option when exact maintenance is too costly. Applicable settings
    include sensor streams, online change-point detection, and
    incremental leave-one-out calculations, with update costs and
    accuracy depending on the estimator and maintained state.
  \item \textbf{Lever G — Hardware- and Cache-Aware Engineering (Flat
    Memory, SIMD, and GPUs):} In many statistical kernels,
    pointer-heavy structures or interpreted loops dominate runtime.
    Cache-conscious and cache-oblivious layouts~\citep{Frigo1999},
    Single-instruction multiple-data (SIMD) vectorization, and
    GPUs~\citep{Suchard2010} serve as
    cross-cutting multipliers (e.g., GPU-accelerated permutation tests
    or SIMD-vectorized DP/FFT), though their gains are workload-dependent
    and do not alter asymptotic bounds.
\end{enumerate}

\section{Assaying the Ore: Six Proof-of-Concept Case Studies}

As illustrative cases of AI-assisted prospecting, Table~\ref{tab:poc-summary}
summarizes six proof-of-concept implementations from different
statistical subfields, drawing on selected levers in Section~3. They
neither cover all seven levers nor constitute a common benchmark suite.

\begin{table}[htbp]
  \centering
  \caption{Overview of six AI-assisted proof-of-concept (PoC) studies (Sections~4.1--4.6).
  The four standalone C PoCs share a unified benchmark setup (Apple M3 Pro,
  macOS~26.6.2, Apple clang~21.0.0, \texttt{-O3 -std=c11}); Generalized Median
  and Online $Q_n$ report their companion-study benchmarks. Comparisons are
  specific to the stated protocol and are not directly comparable across rows.}
  \label{tab:poc-summary}
  \small
  \begin{tabular}{@{}
    >{\raggedright\arraybackslash}p{3.5cm}
    >{\raggedright\arraybackslash}p{2.7cm}
    >{\raggedright\arraybackslash}p{3.6cm}
    >{\raggedright\arraybackslash}p{4.4cm}@{}}
    \toprule
    \textbf{Problem} & \textbf{Prevailing Default} & \textbf{CS Lever}
    & \textbf{Headline Result} \\
    \midrule
    Generalized Median \citep{Wilde2013,Nunkesser2026gm} &
    Stochastic subset sampling & Bitwise Gray-code enumeration
    (Levers~D~\&~G) & Full enumeration faster than C unranking above
    $\sim$18,000--23,000 sampled subsets \\
    \addlinespace
    Online $Q_n$ Scale \citep{Epicoco2022,Nunkesser2026qn} &
    Quantile sketches or batch recomputation & Sliding-window rank
    invariance (Levers~B, F~\&~G) & \textbf{2.22M} vs.\ 0.490M
    updates/s ($n{=}25$, exact reference) \\
    \addlinespace
    $L_0$ Non-Negative Best-Subset \citep{Friedman2010,Slawski2013} &
    Nonnegative penalized paths & Gram-matrix
    NNLS branch-and-bound \citep{LandDoig1960} (Lever C) &
    Refitted \texttt{L0Learn} paths have $>1\%$ higher RSS on
    \textbf{28/30} correlated instances \\
    \addlinespace
    Friedman Rank-Sum Tests \citep{Eisinga2017} &
    Exact or asymptotic pairwise tests & Direct / box-sum / tuple DP
    (Lever E) & \textbf{1.41\,ms} vs.\ $287.52$\,ms for one
    pairwise $p$-value, different arithmetic \\
    \addlinespace
    Ising Goodness-of-Fit \& $\log Z$ \citep{MartinDelCampo2017} &
    Markov-basis MCMC & Transfer-matrix DP (Levers E \& F) &
    \textbf{29.47\,ms} vs.\ 505.39\,ms ($8{\times}8$ histogram;
    \texttt{double} vs.\ integer) \\
    \addlinespace
    U-Statistic Variance \citep{Hoeffding1948} &
    Generic jackknife or bootstrap & Sorted prefix sums
    (Lever B) & \textbf{0.021\,ms} C vs.\ 45.59\,ms R ($n{=}1{,}000$;
    rescaled jackknife) \\
    \bottomrule
  \end{tabular}
\end{table}

\subsection{Generalized Median Estimators (Levers D \& G)}
\paragraph{Statistical problem}
Generalized median estimators compute the median of a kernel over all
$\binom{n}{k}$ subsets of size $k$ from $n$ observations (for example,
subset means for location or subset variances for scale), avoiding
sensitivity to outliers at combinatorial cost.

\paragraph{Existing baselines}
Standard practice uses stochastic subset sampling to avoid enumerating
all $\binom{n}{k}$ subsets~\citep{Wilde2013}. Our benchmarks compare
against compiled-C lexicographic unranking (sampling via combinatorial
rank decoding), R-based Monte Carlo subsampling ($B{=}500$ subsets drawn
with replacement), and the workload reported by \citet{Wilde2013}
($32{,}160$--$45{,}420$ sampled subsets at tolerance $\epsilon{=}0.01$).

\paragraph{Lever-based approach}
Our companion preprint~\citep{Nunkesser2026gm} uses 64-bit subset
representations and Gray-code / Gosper enumeration (Levers~D \& G),
keeping the $\mathcal{O}(\binom{n}{k})$ worst-case bound while
minimizing per-subset constant factors.

\paragraph{Trade-offs and key takeaways}
On \citet{Wilde2013}'s $n{=}29, k{=}5$ benchmark, compiled-C bitwise
enumeration finishes in under a millisecond and becomes faster than
compiled-C lexicographic unranking above roughly $18{,}000$--$23{,}000$
sampled subsets (rank generation excluded; workload comparison rather
than a direct timing of Wilde and Grimshaw's implementation). Exact
enumeration pays off whenever high accuracy is required or $\binom{n}{k}$
is moderate, eliminating subset-sampling variance altogether (yielding a
scenario-specific $2.15\%$ MSE reduction over $B{=}500$ Monte Carlo draws
in the companion study's contaminated-mixture simulations). Conversely,
when small sample budgets suffice or $\binom{n}{k}$ grows too large for
exhaustive traversal, stochastic subsampling remains substantially
faster, and single-register bit tricks restrict the subset universe to
the machine word.

\subsection{Streaming \texorpdfstring{$Q_n$}{Qn} Scale Estimation (Levers B, F \& G)}
\paragraph{Statistical problem}
Maintain the robust Rousseeuw--Croux $Q_n$ scale estimator (a
low-order-statistic quantile of all $\binom{n}{2}$ pairwise differences
$|x_i - x_j|$) over a sliding window of length $n$ as each new
observation arrives.

\paragraph{Existing baselines}
Prior streaming algorithms either recompute or maintain exact sorted
structures via Fast $Q_n$ (FQN)~\citep{Cafaro2021}, or trade exactness
for approximate quantile sketches via Approximate Fast $Q_n$ (AFQN;
\citealp{Epicoco2022}). Both implementations, alongside an offline
batch reference, serve as our baselines.

\paragraph{Lever-based approach}
As detailed in our companion study~\citep{Nunkesser2026qn}, consecutive
windows of length $n$ share $n-1$ observations and
$\binom{n-1}{2}/\binom{n}{2}=(n-2)/n$ of their pairwise differences
($92\%$ for $n{=}25$, $\approx 96.1\%$ for $n{=}51$). Exploiting this
sliding-window rank invariance with $\mathcal{O}(\log n)$ dual-rank
checks and row-heap / frontier selection (Levers~B, F \& G) updates the
exact order statistic in $\mathcal{O}(n \log n)$ per step without
rebuilding all $\binom{n}{2}$ differences.

\paragraph{Trade-offs and key takeaways}
In the companion study, no discrepancy was observed against an offline
batch reference across its multi-regime test streams. On small-to-moderate
sliding windows, exploiting rank invariance outperforms both the exact
FQN reference and the approximate AFQN sketch in the companion study's
implementation-level benchmarks ($2.22\text{M}$ vs.\
$0.490\text{M updates/s}$ against FQN at $n{=}25$; AFQN is approximate,
and measured ratios are not universal algorithm-only speedups). Because
per-step maintenance still grows with window length, the exact approach
is most advantageous on small-to-moderate windows where exactness is
required; for very large windows or tight memory budgets, approximate
quantile sketches remain attractive.

\subsection{\texorpdfstring{$L_0$}{L0} Non-Negative Best-Subset Regression (Lever C)}
\paragraph{Statistical problem}
Given $n$ observations and $p$ predictors, sparse non-negative least
squares (NNLS)~\citep{Slawski2013} seeks
$\min_{\|\beta\|_0\le k,\, \beta \ge 0} \|y - X\beta\|_2^2$, minimizing
the residual sum of squares (RSS) under non-negativity and cardinality
at most $k$.

\paragraph{Existing baselines}
Statistical defaults include $L_1$-penalized NNLS via
\texttt{glmnet}~4.1-8~\citep{Friedman2010} and $L_0$-penalized
coordinate descent via \texttt{L0Learn}~2.1.0~\citep{Hazimeh2023}
(both configured with non-negative coefficients and no intercept). For
exactness and solver checks, we also benchmark against our exhaustive C
baseline, exhaustive QR-decomposition enumeration, and a single-threaded
big-$M$ mixed-integer quadratic program (MIQP, $M{=}100$) in
\texttt{SCIP}~10.0.

\paragraph{Lever-based approach}
Our C PoC precomputes the Gram matrix $X^\top X$ and $X^\top y$,
warm-starts with greedy forward selection, and runs branch-and-bound
(Lever~C) using NNLS relaxations as lower bounds. Relaxing the
cardinality constraint yields a valid lower bound in exact arithmetic,
though the NNLS subproblems use floating-point solves.

\paragraph{Trade-offs and key takeaways}
The branch-and-bound PoC matched exhaustive enumeration at $p{=}14, k{=}3$
and across all 30 high-collinearity instances
($n{=}50, p{=}20, k{=}5, \rho{=}0.98$, with a subset cross-checked via QR
enumeration), and agreed with the single-threaded \texttt{SCIP}~10.0 MIQP
formulation on all tested runs. Its main advantage emerges under strong
predictor correlation: whereas penalized paths (\texttt{glmnet},
\texttt{L0Learn}) are fast and match the exact solution on easier,
moderately correlated designs, they suffer from $L_1$ shrinkage or
coordinate-descent local optima under collinearity---even NNLS-refitted
\texttt{L0Learn} paths exceeded the exact RSS by $>1\%$ on 28 of 30
strongly correlated instances (median gap $42.6\%$). Compared with the
generic MIQP solver, the specialized Gram-matrix BnB was orders of
magnitude faster on these small-to-moderate $(p,k)$ problems. Conversely,
heuristic paths remain preferable when $(p,k)$ grows beyond the
combinatorial reach of BnB or when near-optimal solutions suffice, and
floating-point NNLS subproblems do not yield a formal numerical
optimality certificate; commercial MIP solvers and larger $(p,k)$ regimes
remain outside the PoC scope.

\subsection{Friedman Pairwise and Joint Range Tests (Lever E)}
\paragraph{Statistical problem}
Compute exact combinatorial null distributions and $p$-values for $N$
blocks of $k$ treatments with untied ranks independently and uniformly
permuted: both pairwise rank-sum differences
$D = R_a - R_b$~\citep{Eisinga2017} and the joint maximum range
$\max_{a,b}|R_a - R_b|$.

\paragraph{Existing baselines}
Direct enumeration scales as $\mathcal{O}((k!)^N)$. As the packaged R
baseline, we benchmark against \texttt{PMCMRplus}~1.9.12
(\texttt{frdAllPairsExactTest} for full pairwise testing and
\texttt{pexactfrsd} for exact two-sided tail probabilities using
high-precision intermediate arithmetic).

\paragraph{Lever-based approach}
We replace $(k!)^N$ enumeration with dynamic programming (DP, Lever~E):
a prefix-sum (\texttt{BoxSum}) DP and a non-negative direct-convolution
tail DP (avoiding box-sum cancellation) for $D = R_a - R_b$, plus a
symmetry-reduced DP over sorted rank tuples for $\max_{a,b}|R_a - R_b|$.

\paragraph{Trade-offs and key takeaways}
Both DP paths agreed with exhaustive $(k!)^N$ enumeration to machine
precision on small $(N,k)$ verification cases and scale to regimes such
as $N{=}200$ that are far beyond direct enumeration. The main trade-off
is numerical rather than asymptotic: the prefix-sum (\texttt{BoxSum}) DP
is fastest for bulk evaluation, but its subtractions suffer from
cancellation and \texttt{double} underflow in extreme tails. Switching to
the non-negative direct-convolution DP avoids cancellation and closely
tracks \texttt{PMCMRplus::pexactfrsd} across tested tails while running
roughly two orders of magnitude faster in C ($1.41\text{\,ms}$ vs.\
$287.52\text{\,ms}$ for a single pairwise tail at $N{=}200, k{=}5$). That
runtime gap largely reflects compiled \texttt{double} arithmetic versus
high-precision intermediate arithmetic in R; whenever extreme-tail
probabilities fall below \texttt{double} range or arbitrary-precision
guarantees are required, high-precision routines remain necessary.

\subsection{Ising Goodness-of-Fit and Partition Function (Levers E \& F)}
\paragraph{Statistical problem}
On an $L \times M$ Ising lattice, compute the exact joint histogram
$C(n_+, S_2)$ of sufficient statistics (positive spins $n_+$ and
agreeing edges $S_2$) for goodness-of-fit testing, as well as the
log-partition function $\log Z$.

\paragraph{Existing baselines}
Direct enumeration scales as $\mathcal{O}(2^{L \times M})$, so
statistical practice often relies on Markov-basis Markov chain Monte
Carlo (MCMC)~\citep{MartinDelCampo2017} or Metropolis--Hastings sampling
via \texttt{IsingSampler}~0.2.4. For exact cross-checks, we also compare
against an independent integer whole-column transfer
reference~\citep{Creswick1995} (with overflow checks) and a factorized
row-transfer implementation~\citep{Baxter1982}.

\paragraph{Lever-based approach}
Our PoC uses cell-by-cell broken-profile transfer-matrix DP over
boundary masks $\{0, \dots, 2^L - 1\}$ (Levers~E \& F), accumulating $C(n_+, S_2)$
and $\log Z$ in \texttt{double} and reducing lattice complexity from
exponential $2^{L \times M}$ to $\mathcal{O}(LM2^L)$ for $\log Z$.

\paragraph{Trade-offs and key takeaways}
Cell-DP counts agreed with $2^{L \times M}$ brute force through
$4{\times}4$ and with the overflow-checked integer column-transfer
reference through $6{\times}6$. On narrow-to-moderate lattices (up to
$8{\times}8$ for the full joint histogram and $18{\times}18$ for
$\log Z$), transfer-matrix DP replaces slow, noisy MCMC sampling
(\texttt{IsingSampler}) with deterministic evaluation in tens to low
hundreds of milliseconds. Within the exact DP family, two implementation
trade-offs stand out: accumulating counts in \texttt{double} is
substantially faster than overflow-checked integer arithmetic
($29.47\text{\,ms}$ vs.\ $505.39\text{\,ms}$ on $8{\times}8$), but
introduces small rounding differences in large counts rather than
integer-exact guarantees; similarly, factorized row transfer outperforms
the simpler cell-by-cell formulation for $\log Z$ on $18{\times}18$
despite sharing the same $\mathcal{O}(LM2^L)$ complexity. Because memory
and runtime grow exponentially in the shorter lattice dimension $L$, MCMC
remains indispensable on wide or high-dimensional graphs.

\subsection{\texorpdfstring{$\mathcal{O}(n \log n)$}{O(n log n)} First-Order U-Statistic Variance Estimation (Lever B)}
\paragraph{Statistical problem}
For Gini's mean difference ($h(x,y) = |x-y|$), define the order-2
U-statistic and row means
\[
  U_n = \binom{n}{2}^{-1}\sum_{i<j}|x_i-x_j|
      = \frac{1}{n}\sum_{i=1}^n g_1(x_i),
  \qquad
  g_1(x_i) = \frac{1}{n-1}\sum_{j \ne i}|x_i-x_j|,
\]
and the first-order asymptotic plug-in variance estimate
\[
  \widehat{\operatorname{Var}}_{\mathrm{asym}}(U_n)
  = \frac{4}{n}\widehat{\sigma}_1^2
  = \frac{4}{n(n-1)}
    \sum_{i=1}^n\bigl(g_1(x_i)-U_n\bigr)^2,
  \qquad
  \widehat{\sigma}_1^2
  = \frac{1}{n-1}\sum_{i=1}^n\bigl(g_1(x_i)-U_n\bigr)^2.
\]

\paragraph{Existing baselines}
Naive computation of all row means $g_1(x_i)$ takes $\mathcal{O}(n^2)$
time. We compare against a quadratic baseline, a sorted R implementation
of \citet{Zenga2004}'s natural unbiased variance estimator,
\texttt{boot::empinf}'s finite-sample delete-one jackknife (which equals
the plug-in estimate multiplied by $((n-1)/(n-2))^2$ for $n>2$), and
\texttt{boot::boot} ($B{=}500$ resamples with an $\mathcal{O}(n \log n)$
Gini kernel).

\paragraph{Lever-based approach}
Sorting $x_{(1)} \le \dots \le x_{(n)}$ and maintaining prefix sums
$P_i = \sum_{j \le i} x_{(j)}$ (Lever~B) yields all $g_1(x_{(i)})$ in a
single $\mathcal{O}(n)$ pass via
$g_1(x_{(i)}) = \frac{1}{n-1}\bigl((2i - n)x_{(i)} - P_i + (P_n - P_i)\bigr)$
with 1-based indexing, reducing overall time complexity from
$\mathcal{O}(n^2)$ to $\mathcal{O}(n \log n)$.

\paragraph{Trade-offs and key takeaways}
The sorted prefix-sum pass matches the naive $\mathcal{O}(n^2)$
computation to near machine precision while eliminating quadratic scaling
(roughly two orders of magnitude faster at $n{=}10{,}000$), and agrees
closely with \citet{Zenga2004}'s finite-sample unbiased estimator as well
as the rescaled delete-one jackknife. Compared with generic resampling
routines in R (\texttt{boot::empinf} and \texttt{boot::boot}),
specialized $\mathcal{O}(n \log n)$ evaluation in C avoids repeated
recomputation and reduces runtime from tens or hundreds of milliseconds
to sub-millisecond scale ($0.021\text{\,ms}$ vs.\ $45.59\text{\,ms}$ at
$n{=}1{,}000$ for the rescaled jackknife). This advantage is strictly
structural: it relies on the order-statistic separability of $|x-y|$ (and
similar rank-decomposable kernels) and targets first-order asymptotic or
jackknife variance, whereas generic bootstrap or jackknife wrappers
remain necessary for arbitrary kernels or full resampling
distributions---and the C-versus-R gap partly reflects implementation
language rather than asymptotics alone.

\paragraph{Synthesis across the six case studies}
Taken together, these six prototypes demonstrate that classical
algorithmic levers still yield substantial improvements across diverse
statistical subfields, while showing where engineering constants,
numerical precision, and baseline definitions govern practical gains.
Section~5 next asks whether similar bottlenecks recur more broadly in
contemporary literature.

\section{The Vein Map: Exploratory Research Agenda}

To test whether the algorithmic levers from Section~3 recur across
contemporary statistical literature, we conducted an exploratory
scoping screen rather than a full systematic review: establishing a
confirmed gap in the state of the art requires a problem-specific
literature search and implementation benchmark (as in Section~4), whereas
the goal here is structured agenda generation. We queried the OpenAlex
database (October--December 2026) using combinations of statistical-method terms
(\emph{robust}, \emph{permutation}, \emph{U-statistic}, \emph{Ising},
\emph{subset}, \emph{partitioning}) and computational-bottleneck
indicators (\emph{computationally infeasible}, \emph{exhaustive},
\emph{Monte Carlo}, \emph{subsampling}, \emph{greedy}, \emph{exact
$p$-values}, \emph{pairwise}). An initial pool of 46 matches was triaged
by domain relevance: 13 non-statistical false positives (e.g., software
engineering, quantum sampling, medical imaging) and 9 peripheral
application-domain papers were excluded, leaving 24 core statistical
candidates across combinatorial enumeration~(7), exact null
distributions~(8), incremental/discrete-likelihood problems~(5), and
discrete optimization/duality~(4).

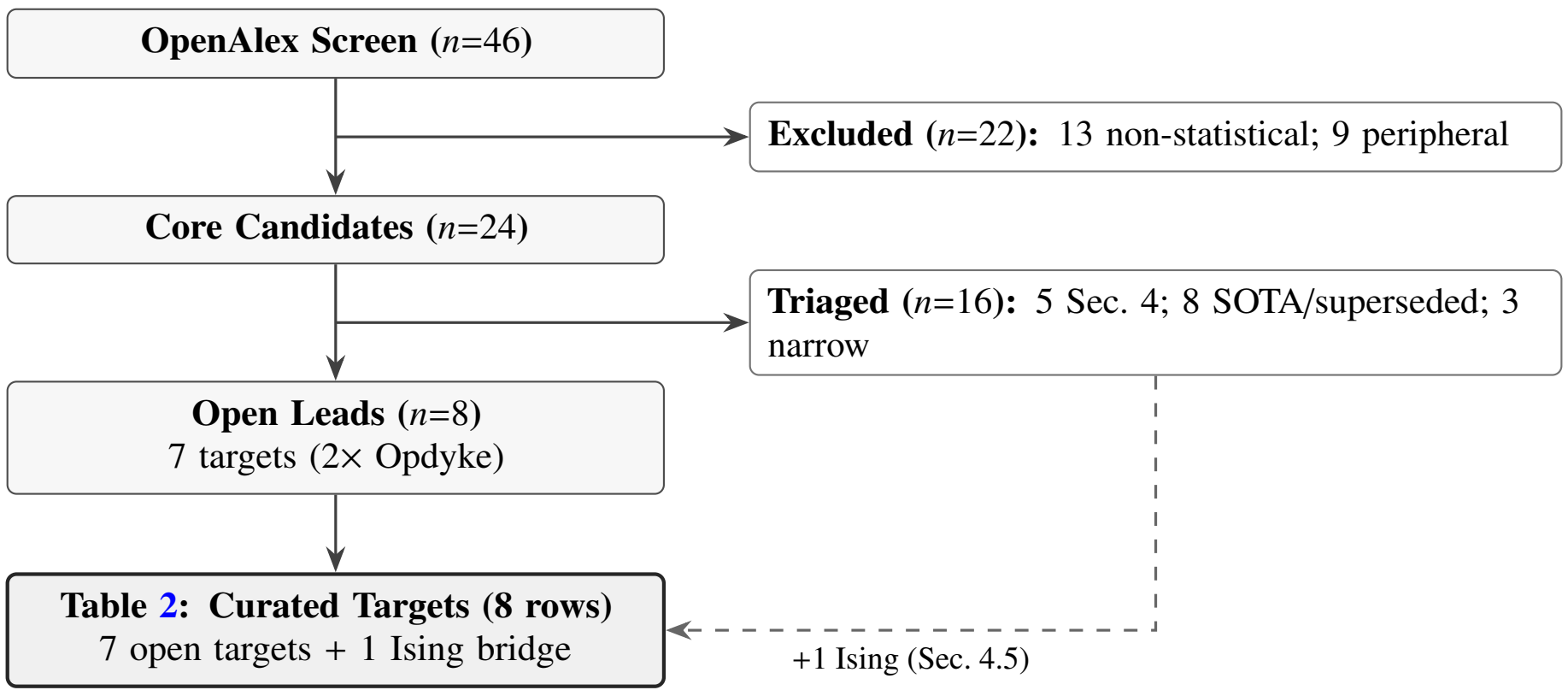
\begin{figure}[!htbp]
  \centering
  \begin{tikzpicture}[
    font=\footnotesize,
    box/.style={
      draw=black!70,
      rounded corners=2pt,
      fill=black!3,
      align=center,
      inner sep=4pt,
      text width=4.8cm
    },
    excl/.style={
      draw=black!55,
      rounded corners=2pt,
      fill=white,
      align=left,
      inner sep=4pt,
      text width=6.0cm
    },
    finalbox/.style={
      draw=black!85,
      thick,
      rounded corners=2pt,
      fill=black!6,
      align=center,
      inner sep=4pt,
      text width=4.8cm
    },
    arr/.style={-{Stealth[length=2mm]}, draw=black!75, semithick},
    darr/.style={-{Stealth[length=2mm]}, draw=black!60, semithick, dashed}
  ]
    \node[box] (screen) {\textbf{OpenAlex Screen ($n{=}46$)}};

    \node[box, below=9mm of screen] (core) {\textbf{Core Candidates ($n{=}24$)}};

    \coordinate (m1) at ($(screen.south)!0.5!(core.north)$);
    \node[excl, right=32mm of m1, anchor=west] (excl1) {\textbf{Excluded ($n{=}22$):} 13 non-statistical; 9 peripheral};

    \node[box, below=9mm of core] (open) {\textbf{Open Leads ($n{=}8$)}\\
      7 targets ($2{\times}$ Opdyke)};

    \coordinate (m2) at ($(core.south)!0.5!(open.north)$);
    \node[excl, right=32mm of m2, anchor=west] (excl2) {\textbf{Triaged ($n{=}16$):} 5 Sec.~4; 8 SOTA/superseded; 3 narrow};

    \node[finalbox, below=6mm of open] (table2) {\textbf{Table~\ref{tab:vein-map}: Curated Targets (8 rows)}\\
      7 open targets + 1 Ising bridge};

    \draw[arr] (screen) -- (core);
    \draw[arr] (m1) -- (excl1.west);
    \draw[arr] (core) -- (open);
    \draw[arr] (m2) -- (excl2.west);
    \draw[arr] (open) -- (table2);
    \draw[darr] (excl2.south) |- node[pos=0.75, below, font=\scriptsize] {$+1$ Ising (Sec.~4.5)} (table2.east);
  \end{tikzpicture}
  \caption{Screening and post-screen triage funnel from the 46 initial
  OpenAlex matches to the eight curated research targets in
  Table~\ref{tab:vein-map}.}
  \label{fig:screening-funnel}
\end{figure}

\paragraph{Post-screen triage of the 24-candidate pool}
A post-screen forward-citation and software-ecosystem check accounts for
all 24 core statistical candidates retained from the 46-match exploratory
screen: five are already explored or contextualized in Section~4
(\citealp{Wilde2013,Eisinga2017,MartinDelCampo2017}; and the two U-statistic
references, \citealp{WangCai2025,HonoreHu2018}), eight are addressed by
packaged state-of-the-art (SOTA) or later methods (\texttt{robustbase::lmrob} for
\citealp{KollerStahel2017}; modern bitwise epistasis for
\citealp{Hemani2011} and \citealp{Wongseree2009}; \texttt{PALM} for
\citealp{Winkler2016} and \citealp{Hinrichs2015}; \texttt{PELT} for
\citealp{Boysen2009}; CRAN packages \texttt{LIC}/\texttt{ELIC}/\texttt{COR}
for \citealp{Guo2022}; and closed-form jitter analysis for
\citealp{Harrison2013}), eight further entries remain open leads, and three
entries (\citealp{Schmidt2016,Ptitsyn2006,Lin2026}) were set
aside as narrow or peripheral geometric/application-specific leads.
Table~\ref{tab:vein-map} curates the resulting eight prioritized
research targets (four top-ranked matches from exploratory OpenAlex
queries plus four additional leads promoted during triage): seven
targets represent the eight open entries (with the two Opdyke entries
sharing one row), and the eighth target is the Ising case counted among the five Section~4 entries,
retained here as a bridge entry because larger-lattice correctness and
integer-count precision remain open (Figure~\ref{fig:screening-funnel}). Their entries should be read as prioritized targets
for problem-specific SOTA audits rather than confirmed algorithmic gaps.

\begin{table}[!htbp]
  \centering
  \caption{Eight curated research targets representing nine entries from
  the 24-candidate pool: the Ising entry is already explored in
  Section~4, and the final row combines two Opdyke entries. Remaining
  opportunities require problem-specific literature reviews.}
  \label{tab:vein-map}
  \small
  \begin{tabular}{@{}
    >{\raggedright\arraybackslash}p{6.5cm}
    >{\raggedright\arraybackslash}p{4.3cm}
    >{\raggedright\arraybackslash}p{3.8cm}@{}}
    \toprule
    \textbf{Statistical Problem} & \textbf{Reference} &
    \textbf{Primary Lever} \\
    \midrule
    Permutation tests with arbitrary distributions & \citet{Ramdas2023}
    & Lever E (DP / FFT) \\
    Sparse \& robust maximum association & \citet{Pfeiffer2025}
    & Lever C (BnB / MIP) \\
    Goodness-of-fit testing for the Ising model &
    \citet{MartinDelCampo2017} & Lever E (DP) \\
    Recursive adaptive partitioning (empirical risk minimization, ERM) & \citet{Tan2026} &
    Lever C (BnB / MIP) \\
    High-breakdown nonlinear regression & \citet{Stromberg1993} &
    Lever C (BnB) \\
    Discrete intractable-likelihood inference & \citet{Matsubara2023} &
    Levers E \& F (DP) \\
    Sequential change-point detection & \citet{Wang2023} &
    Levers B \& F (Streaming) \\
    Fast bootstraps \& permutation tests & \citet{Opdyke2003,Opdyke2013} &
    Levers E \& G (DP / C) \\
    \bottomrule
  \end{tabular}
\end{table}

\paragraph{SOTA-check and opportunity for the curated targets}
For each target in Table~\ref{tab:vein-map}, the list below pairs the
required state-of-the-art check with the specific algorithmic
opportunity to investigate:
\begin{itemize}
  \setlength{\itemsep}{1pt}\setlength{\parskip}{0pt}\setlength{\parsep}{0pt}
  \item \textbf{\citet{Ramdas2023}:} Check existing exact solvers for
    structured permutation groups; where symmetry or subgroup structure
    is present, test DP or FFT convolution to replace Monte Carlo
    draws.
  \item \textbf{\citet{Pfeiffer2025}:} Benchmark its proposed
    heuristic against certified global BnB and MIP solvers; if a gap
    remains under high collinearity, exploit Lever~C bounds for exact
    sparse recovery.
  \item \textbf{\citet{MartinDelCampo2017}:} Our PoC explores a
    transfer-DP alternative; larger-lattice correctness and
    integer-count precision remain to be established.
  \item \textbf{\citet{Tan2026}:} Compare against existing optimal
    decision tree solvers to isolate the optimizer bottleneck, and test
    whether specialized BnB/MIP pruning closes remaining
    statistical--computational gaps.
  \item \textbf{\citet{Stromberg1993}:} Evaluate global
    branch-and-bound and nonlinear relaxations against heuristic
    $p$-point elemental-set subsampling.
  \item \textbf{\citet{Matsubara2023}:} Assess exact transfer-DP
    normalization on locally coupled discrete state spaces versus
    divergence-based workarounds.
  \item \textbf{\citet{Wang2023}:} Audit incremental rank/quantile
    structures and sliding-window invariance for the power--compute
    trade-off.
  \item \textbf{\citet{Opdyke2003,Opdyke2013}:} Benchmark open
    C/R/Python implementations and exact DP/FFT null distributions
    against SAS-bound resampling.
\end{itemize}

\section{Discussion, Limitations, and Outlook}

The preceding sections combined AI-assisted prospecting, a working toolkit
of classical levers, six illustrative PoCs, and an exploratory agenda.
Before drawing conclusions from them, we first clarify what these results
do and do not support: the scope of the verification and benchmark claims
and the reproducibility of the artifacts. We then place the work in its
disciplinary context through an exploratory citation check, and finally
discuss how systematic reviews and comparative evaluation can build on this
agenda.

\subsection{Scope, Verification Boundaries, and Reproducibility}
The six illustrative case studies show how AI-assisted prospecting can
connect selected statistical problems with established algorithmic
reformulations and surface promising prototypes. They report gains on
tested instances, but do not constitute a systematic survey or a common
benchmark suite. Here,
``exact'' refers to complete coverage of the relevant combinatorial
search space (for example, by enumeration, branch-and-bound, or dynamic
programming), not to arbitrary-precision arithmetic or a formal numerical
certificate. Each result has an explicit verification
scope: the $L_0$-NNLS implementation matched exhaustive enumeration at
$p{=}14, k{=}3$ and the 30 correlated instances matched exhaustive
search; Friedman DP results matched $(k!)^N$ enumeration on the tested small $(N,k)$
cases; the Ising histogram matched brute force through $4{\times}4$
using \texttt{double} accumulators; and U-statistic variance matched the
quadratic baseline on tested inputs. The companion $Q_n$ study reports no
discrepancy against an offline batch reference on its test streams. Floating-point arithmetic and
finite solver tolerances remain relevant to the numerical results.

Reported timings are implementation- and platform-specific. The four
standalone C PoCs (BnB sparse NNLS, Friedman,
Ising, U-statistic) share a unified hardware and compiler environment
(Apple M3 Pro, macOS~26.6.2, Apple clang~21.0.0, \texttt{-O3 -std=c11}),
whereas generalized-median and $Q_n$ results derive from separate
companion protocols. Ratios against baselines are meaningful only for
the stated implementation, workload, and protocol; in particular, they
should not be interpreted as universal algorithm-only speedups.

The standalone C prototypes and R benchmark scripts are available from the author upon reasonable request.

\subsection{Disciplinary Silos in Citation Patterns}
An exploratory OpenAlex citation check (December 2026) on our foundational references
indicates a persistent disciplinary silo rather than a uniform decline in
interest. Purely algorithmic and geometric primitives remain heavily
concentrated in computer science (\citet{Chazelle1985}: 235 of 283
citations in computer science vs.\ 16 in mathematics;
\citet{EdelsbrunnerGuibas1989}: 185 of 217 vs.\ 15; while
\citet{JohnsonMizoguchi1978} dipped to 9 citations in the 2010s before
rising to 20 in the 2020s). By contrast, once wrapped into packaged
statistical methods, such ideas accumulate broad impact across applied
sciences, medicine, and mathematics (\citet{MehtaPatel1983}: 1,267
citations; \citet{Rousseeuw1993}: 3,213 citations). Quantifying this
cross-disciplinary transfer gap systematically across venues and
software ecosystems is a promising direction for future bibliometric
work.

\subsection{Systematic Reviews in an Accelerated Research Cycle}
Finally, our exploratory screen in Section~5 is designed for agenda
generation rather than exhaustive coverage. A full systematic
literature review (SLR) across computational statistics, biostatistics,
and econometrics is a natural follow-up for assessing remaining
algorithmic opportunities. In particular, a systematic review of
geometric methods and their available implementations could identify
candidates under Lever A; promising candidates would then require
problem-specific comparisons against the state of the art. In our
experience, AI-assisted research workflows have
compressed the cycle from surfacing a statistical bottleneck and
auditing the state of the art to mapping it onto computer science
levers, prototyping, and benchmarking, consistent with the structured
workflow described in our prior work
\citep{nunkesser2026airesearch,nunkesser2026evidencegated}. This paper
does not quantify that acceleration against a non-AI control. In this
fast-moving landscape, this proof-of-concept portfolio offers an initial
roadmap for community validation while comprehensive systematic reviews
proceed in parallel.

\bibliographystyle{elsarticle-harv}
\bibliography{still-a-gold-mine}

@incollection{Shamos1976,
  author    = {Shamos, Michael Ian},
  title     = {Geometry and Statistics: Problems at the Interface},
  booktitle = {Algorithms and Complexity: New Directions and Recent Results},
  publisher = {Academic Press},
  year      = {1976},
  editor    = {Traub, J. F.},
  pages     = {251--280},
  address   = {New York}
}

@article{Rousseeuw1993,
  author  = {Rousseeuw, Peter J. and Croux, Christophe},
  title   = {Alternatives to the Median Absolute Deviation},
  journal = {Journal of the American Statistical Association},
  year    = {1993},
  volume  = {88},
  number  = {424},
  pages   = {1273--1283},
  doi     = {10.1080/01621459.1993.10476408}
}

@article{RousseeuwHubert2015,
  author  = {Rousseeuw, Peter J. and Hubert, Mia},
  title   = {Statistical depth meets computational geometry: a short survey},
  journal = {arXiv preprint arXiv:1508.03828},
  year    = {2015},
  doi     = {10.48550/arXiv.1508.03828}
}

@article{Croux1994,
  author  = {Croux, Christophe and Rousseeuw, Peter J. and H\"{o}ssjer, Ola},
  title   = {Generalized {S}-Estimators},
  journal = {Journal of the American Statistical Association},
  year    = {1994},
  volume  = {89},
  number  = {428},
  pages   = {1271--1281},
  doi     = {10.1080/01621459.1994.10476867}
}

@article{Bernholt2007,
  author  = {Bernholt, Thorsten and Nunkesser, Robin and Schettlinger, Karen},
  title   = {Computing the Least Quartile Difference Estimator in the Plane},
  journal = {Computational Statistics \& Data Analysis},
  year    = {2007},
  volume  = {52},
  number  = {2},
  pages   = {763--772},
  doi     = {10.1016/j.csda.2006.12.039}
}

@article{Hoeffding1948,
  author  = {Hoeffding, Wassily},
  title   = {A Class of Statistics with Asymptotically Normal Distribution},
  journal = {The Annals of Mathematical Statistics},
  year    = {1948},
  volume  = {19},
  number  = {3},
  pages   = {293--325},
  doi     = {10.1214/aoms/1177730196}
}

@article{Hazimeh2023,
  author  = {Hazimeh, Hussein and Mazumder, Rahul and Nonet, Tim},
  title   = {{L0Learn}: A Scalable Package for Sparse Learning using {$L_0$} Regularization},
  journal = {Journal of Machine Learning Research},
  year    = {2023},
  volume  = {24},
  number  = {205},
  pages   = {1--8},
  url     = {https://jmlr.org/papers/v24/22-0189.html}
}

@book{Baxter1982,
  author    = {Baxter, Rodney J.},
  title     = {Exactly Solved Models in Statistical Mechanics},
  publisher = {Academic Press},
  year      = {1982}
}

@article{Creswick1995,
  author  = {Creswick, R. J.},
  title   = {Transfer matrix for the restricted canonical and microcanonical ensembles},
  journal = {Physical Review E},
  year    = {1995},
  volume  = {52},
  number  = {6},
  pages   = {R5735--R5738},
  doi     = {10.1103/PhysRevE.52.R5735}
}

@article{Zenga2004,
  author  = {Zenga, Michele and Polisicchio, Marcella and Greselin, Francesca},
  title   = {The variance of {Gini}'s mean difference and its estimators},
  journal = {Statistica},
  year    = {2004},
  volume  = {64},
  number  = {3},
  pages   = {455--475},
  doi     = {10.6092/issn.1973-2201/50}
}

@article{Wilde2013,
  author  = {Wilde, Sarah L. and Grimshaw, Scott D.},
  title   = {Efficient Computation of Generalized Median Estimators},
  journal = {Computational Statistics},
  year    = {2013},
  volume  = {28},
  number  = {1},
  pages   = {307--317},
  doi     = {10.1007/s00180-011-0300-2}
}

@article{Nunkesser2009,
  author  = {Nunkesser, Robin and Schettlinger, Karen and Fried, Roland and Gather, Ursula},
  title   = {Online Analysis of Time Series by the {$Q_n$} Estimator},
  journal = {Computational Statistics \& Data Analysis},
  year    = {2009},
  volume  = {53},
  number  = {6},
  pages   = {2354--2362},
  doi     = {10.1016/j.csda.2008.02.027}
}

@article{Cafaro2021,
  author  = {Cafaro, Massimo and Melle, Catiuscia and Pulimeno, Marco and Epicoco, Italo},
  title   = {Fast Online Computation of the {$Q_n$} Estimator with Applications to the Detection of Outliers in Data Streams},
  journal = {Expert Systems with Applications},
  year    = {2021},
  volume  = {164},
  pages   = {113831},
  doi     = {10.1016/j.eswa.2020.113831}
}

@article{Epicoco2022,
  author  = {Epicoco, Italo and Melle, Catiuscia and Cafaro, Massimo and Pulimeno, Marco},
  title   = {{AFQN}: Approximate {$Q_n$} Estimation in Data Streams},
  journal = {Applied Intelligence},
  year    = {2022},
  volume  = {52},
  pages   = {5082--5099},
  doi     = {10.1007/s10489-021-02614-w}
}

@article{Ramdas2023,
  author  = {Ramdas, Aaditya and Barber, Rina Foygel and Cand\`{e}s, Emmanuel J. and Tibshirani, Ryan J.},
  title   = {Permutation Tests Using Arbitrary Permutation Distributions},
  journal = {Sankhya A},
  year    = {2023},
  volume  = {85},
  number  = {2},
  pages   = {1156--1177},
  doi     = {10.1007/s13171-023-00308-8}
}

@article{Pfeiffer2025,
  author  = {Pfeiffer, Pia and Alfons, Andreas and Filzmoser, Peter},
  title   = {Efficient Computation of Sparse and Robust Maximum Association Estimators},
  journal = {Computational Statistics \& Data Analysis},
  year    = {2025},
  volume  = {207},
  pages   = {108133},
  doi     = {10.1016/j.csda.2025.108133}
}

@article{MartinDelCampo2017,
  author  = {Mart\'{i}n del Campo, Abraham and Cepeda, Sarah and Uhler, Caroline},
  title   = {Exact Goodness-of-Fit Testing for the {Ising} Model},
  journal = {Scandinavian Journal of Statistics},
  year    = {2017},
  volume  = {44},
  number  = {2},
  pages   = {285--306},
  doi     = {10.1111/sjos.12251}
}

@article{Tan2026,
  author  = {Tan, Yan Shuo and Klusowski, Jason M. and Balasubramanian, Krishnakumar},
  title   = {Statistical-Computational Trade-offs for Recursive Adaptive Partitioning Estimators},
  journal = {The Annals of Statistics},
  year    = {2026},
  volume  = {54},
  number  = {3},
  pages   = {1262--1288},
  doi     = {10.1214/25-aos2603}
}

@article{Eisinga2017,
  author  = {Eisinga, Rob and Heskes, Tom and Pelzer, Ben and te Grotenhuis, Manfred},
  title   = {Exact $p$-values for pairwise comparison of {Friedman} rank sums, with application to comparing classifiers},
  journal = {BMC Bioinformatics},
  year    = {2017},
  volume  = {18},
  number  = {1},
  pages   = {68},
  doi     = {10.1186/s12859-017-1486-2}
}

@inproceedings{zheng-etal-2025-automation,
  author    = {Zheng, Tianshi and Deng, Zheye and Tsang, Hong Ting and
               Wang, Weiqi and Bai, Jiaxin and Wang, Zihao and Song, Yangqiu},
  title     = {From Automation to Autonomy: A Survey on Large Language Models in Scientific Discovery},
  booktitle = {Proceedings of the 2025 Conference on Empirical Methods in Natural Language Processing},
  year      = {2025},
  pages     = {17733--17750},
  publisher = {Association for Computational Linguistics},
  doi       = {10.18653/v1/2025.emnlp-main.895}
}

@inproceedings{nunkesser2026airesearch,
  author    = {Nunkesser, Robin},
  title     = {{AI}-Augmented Research Software Engineering: A Structured Experience Report from the Development of a {Python} Package},
  booktitle = {Proceedings of the 21st International Conference on Software Technologies},
  year      = {2026},
  pages     = {246--253},
  publisher = {SciTePress},
  doi       = {10.5220/0015215700004088}
}

@inproceedings{nunkesser2026evidencegated,
  author    = {Nunkesser, Robin},
  title     = {Evidence-Gated Agentic Delivery: An Essence-Based Reference Model for Hybrid Human-Agent Software Processes},
  booktitle = {Proceedings of the 21st International Conference on Software Technologies},
  year      = {2026},
  pages     = {63--74},
  publisher = {SciTePress},
  doi       = {10.5220/0015215300004088}
}

@article{EdelsbrunnerGuibas1989,
  author  = {Edelsbrunner, Herbert and Guibas, Leonidas J.},
  title   = {Topologically Sweeping an Arrangement},
  journal = {Journal of Computer and System Sciences},
  year    = {1989},
  volume  = {38},
  number  = {1},
  pages   = {165--194},
  doi     = {10.1016/0022-0000(89)90038-x}
}

@inproceedings{Megiddo1981,
  author    = {Megiddo, Nimrod},
  title     = {Applying Parallel Computation Algorithms in the Design of Serial Algorithms},
  booktitle = {22nd Annual Symposium on Foundations of Computer Science (SFCS 1981)},
  year      = {1981},
  pages     = {399--408},
  doi       = {10.1109/sfcs.1981.11}
}

@article{Rousseeuw1984,
  author  = {Rousseeuw, Peter J.},
  title   = {Least Median of Squares Regression},
  journal = {Journal of the American Statistical Association},
  year    = {1984},
  volume  = {79},
  number  = {388},
  pages   = {871--880},
  doi     = {10.1080/01621459.1984.10477105}
}

@article{Bertsimas2016,
  author  = {Bertsimas, Dimitris and King, Angela and Mazumder, Rahul},
  title   = {Best Subset Selection via a Modern Optimization Lens},
  journal = {The Annals of Statistics},
  year    = {2016},
  volume  = {44},
  number  = {2},
  pages   = {813--852},
  doi     = {10.1214/15-aos1388}
}

@article{BertsimasDunn2017,
  author  = {Bertsimas, Dimitris and Dunn, Jack},
  title   = {Optimal Classification Trees},
  journal = {Machine Learning},
  year    = {2017},
  volume  = {106},
  pages   = {1039--1082},
  doi     = {10.1007/s10994-017-5633-9}
}

@article{MehtaPatel1983,
  author  = {Mehta, Cyrus R. and Patel, Nitin R.},
  title   = {A Network Algorithm for Performing {Fisher}'s Exact Test in $r \times c$ Contingency Tables},
  journal = {Journal of the American Statistical Association},
  year    = {1983},
  volume  = {78},
  number  = {382},
  pages   = {427--434},
  doi     = {10.2307/2288652}
}

@article{GreenwaldKhanna2001,
  author  = {Greenwald, Michael and Khanna, Sanjeev},
  title   = {Space-Efficient Online Computation of Quantile Summaries},
  journal = {ACM SIGMOD Record},
  year    = {2001},
  volume  = {30},
  number  = {2},
  pages   = {58--66},
  doi     = {10.1145/376284.375670}
}

@article{JohnsonMizoguchi1978,
  author  = {Johnson, Donald B. and Mizoguchi, Tetsuo},
  title   = {Selecting the {$K$}th element in {$X + Y$} and {$X_1 + X_2 + \dots + X_m$}},
  journal = {SIAM Journal on Computing},
  year    = {1978},
  volume  = {7},
  number  = {2},
  pages   = {147--153},
  doi     = {10.1137/0207013}
}

@article{Chazelle1985,
  author  = {Chazelle, Bernard and Guibas, Leonidas J. and Lee, D. T.},
  title   = {The Power of Geometric Duality},
  journal = {BIT Numerical Mathematics},
  year    = {1985},
  volume  = {25},
  number  = {1},
  pages   = {76--90},
  doi     = {10.1007/bf01934990}
}

@techreport{Gosper1972,
  author      = {Beeler, Michael and Gosper, R. William and Schroeppel, Richard},
  title       = {{HAKMEM}},
  institution = {MIT Artificial Intelligence Laboratory},
  number      = {Memo 239},
  year        = {1972}
}

@book{Knuth2011,
  author    = {Knuth, Donald E.},
  title     = {The Art of Computer Programming, Volume 4A: Combinatorial Algorithms, Part 1},
  publisher = {Addison-Wesley Professional},
  year      = {2011}
}

@article{LandDoig1960,
  author  = {Land, Ailsa H. and Doig, Alison G.},
  title   = {An Automatic Method of Solving Discrete Programming Problems},
  journal = {Econometrica},
  year    = {1960},
  volume  = {28},
  number  = {3},
  pages   = {497--520},
  doi     = {10.2307/1910129}
}

@article{PadbergRinaldi1991,
  author  = {Padberg, Manfred and Rinaldi, Giovanni},
  title   = {A Branch-and-Cut Algorithm for the Resolution of Large-Scale Symmetric Traveling Salesman Problems},
  journal = {SIAM Review},
  year    = {1991},
  volume  = {33},
  number  = {1},
  pages   = {60--100},
  doi     = {10.1137/1033004}
}

@article{MarquesSilva1999,
  author  = {Marques-Silva, Jo{\~a}o P. and Sakallah, Karem A.},
  title   = {{GRASP}: A Search Algorithm for Propositional Satisfiability},
  journal = {IEEE Transactions on Computers},
  year    = {1999},
  volume  = {48},
  number  = {5},
  pages   = {506--521},
  doi     = {10.1109/12.769433}
}

@article{CooleyTukey1965,
  author  = {Cooley, James W. and Tukey, John W.},
  title   = {An Algorithm for the Machine Calculation of Complex {Fourier} Series},
  journal = {Mathematics of Computation},
  year    = {1965},
  volume  = {19},
  number  = {90},
  pages   = {297--301},
  doi     = {10.1090/s0025-5718-1965-0178586-1}
}

@article{Welford1962,
  author  = {Welford, B. P.},
  title   = {Note on a Method for Calculating Corrected Sums of Squares and Products},
  journal = {Technometrics},
  year    = {1962},
  volume  = {4},
  number  = {3},
  pages   = {419--420},
  doi     = {10.1080/00401706.1962.10490022}
}

@inproceedings{Frigo1999,
  author    = {Frigo, Matteo and Leiserson, Charles E. and Prokop, Harald and Ramachandran, Sridhar},
  title     = {Cache-Oblivious Algorithms},
  booktitle = {40th Annual Symposium on Foundations of Computer Science (FOCS 1999)},
  year      = {1999},
  pages     = {285--297},
  doi       = {10.1109/sffcs.1999.814600}
}

@article{Suchard2010,
  author  = {Suchard, Marc A. and Wang, Quanli and Chan, Cliburn and Frelinger, Jacob and Cron, Andrew and West, Mike},
  title   = {Understanding {GPU} Programming for Statistical Computation: Studies in Massively Parallel Massive Mixtures},
  journal = {Journal of Computational and Graphical Statistics},
  year    = {2010},
  volume  = {19},
  number  = {2},
  pages   = {419--438},
  doi     = {10.1198/jcgs.2010.10016}
}

@article{Nunkesser2026gm,
  author  = {Nunkesser, Robin},
  title   = {Revisiting Generalized Median Estimators: Exact Bitwise Computation and {Gray} Code Acceleration},
  journal = {arXiv preprint arXiv:2611.26848},
  year    = {2026},
  doi     = {10.48550/arXiv.2611.26848}
}

@article{Nunkesser2026qn,
  author  = {Nunkesser, Robin},
  title   = {Exact Online {$Q_n$} Estimation: Exploiting Sliding-Window Rank Invariance},
  journal = {arXiv preprint arXiv:2611.26852},
  year    = {2026},
  doi     = {10.48550/arXiv.2611.26852}
}

@article{Slawski2013,
  author  = {Slawski, Martin and Hein, Matthias},
  title   = {Non-negative Least Squares for High-Dimensional Linear Models: Consistency and Sparse Recovery Without Regularization},
  journal = {Electronic Journal of Statistics},
  year    = {2013},
  volume  = {7},
  pages   = {3004--3056},
  doi     = {10.1214/13-ejs868}
}

@article{Friedman2010,
  author  = {Friedman, Jerome and Hastie, Trevor and Tibshirani, Robert},
  title   = {Regularization Paths for Generalized Linear Models via Coordinate Descent},
  journal = {Journal of Statistical Software},
  year    = {2010},
  volume  = {33},
  number  = {1},
  pages   = {1--22},
  doi     = {10.18637/jss.v033.i01}
}

@article{Stromberg1993,
  author  = {Stromberg, Arnold J.},
  title   = {Computation of High Breakdown Nonlinear Regression Parameters},
  journal = {Journal of the American Statistical Association},
  year    = {1993},
  volume  = {88},
  number  = {421},
  pages   = {237--244},
  doi     = {10.1080/01621459.1993.10594315}
}

@article{Guo2022,
  author  = {Guo, Guangbao and Sun, Yue and Qian, Guoqi and Wang, Qian},
  title   = {{LIC} Criterion for Optimal Subset Selection in Distributed Interval Estimation},
  journal = {Journal of Applied Statistics},
  year    = {2023},
  volume  = {50},
  number  = {9},
  pages   = {1900--1920},
  doi     = {10.1080/02664763.2022.2053949}
}

@article{Schmidt2016,
  author  = {Schmidt, Kathleen L. and Smith, Ralph C.},
  title   = {A Parameter Subset Selection Algorithm for Mixed-Effects Models},
  journal = {International Journal for Uncertainty Quantification},
  year    = {2016},
  volume  = {6},
  number  = {5},
  pages   = {405--416},
  doi     = {10.1615/int.j.uncertaintyquantification.2016016469}
}

@article{Opdyke2013,
  author  = {Opdyke, John D.},
  title   = {Bootstraps, Permutation Tests, and Sampling Orders of Magnitude Faster Using {SAS}},
  journal = {WIREs Computational Statistics},
  year    = {2013},
  volume  = {5},
  number  = {5},
  pages   = {391--405},
  doi     = {10.1002/wics.1266}
}

@article{Harrison2013,
  author  = {Harrison, Matthew T.},
  title   = {Accelerated Spike Resampling for Accurate Multiple Testing Controls},
  journal = {Neural Computation},
  year    = {2013},
  volume  = {25},
  number  = {2},
  pages   = {418--449},
  doi     = {10.1162/neco_a_00399}
}

@article{Ptitsyn2006,
  author  = {Ptitsyn, Andrey A. and Zvonic, Sanjin and Gimble, Jeffrey M.},
  title   = {Permutation Test for Periodicity in Short Time Series Data},
  journal = {BMC Bioinformatics},
  year    = {2006},
  volume  = {7},
  number  = {S2},
  pages   = {S10},
  doi     = {10.1186/1471-2105-7-s2-s10}
}

@article{Opdyke2003,
  author  = {Opdyke, J. D.},
  title   = {Fast Permutation Tests that Maximize Power Under Conventional {Monte Carlo} Sampling for Pairwise and Multiple Comparisons},
  journal = {Journal of Modern Applied Statistical Methods},
  year    = {2003},
  volume  = {2},
  number  = {1},
  pages   = {27--49},
  doi     = {10.22237/jmasm/1051747500}
}

@article{Wang2023,
  author  = {Wang, Haoyun and Xie, Yao},
  title   = {Sequential Change-Point Detection: Computation Versus Statistical Performance},
  journal = {WIREs Computational Statistics},
  year    = {2024},
  volume  = {16},
  number  = {1},
  pages   = {e1628},
  doi     = {10.1002/wics.1628}
}

@article{Matsubara2023,
  author  = {Matsubara, Takuo and Knoblauch, Jeremias and Briol, Fran\c{c}ois-Xavier and Oates, Chris J.},
  title   = {Generalized {Bayesian} Inference for Discrete Intractable Likelihood},
  journal = {Journal of the American Statistical Association},
  year    = {2024},
  volume  = {119},
  number  = {547},
  pages   = {2345--2355},
  doi     = {10.1080/01621459.2023.2257891}
}

@article{Lin2026,
  author  = {Lin, Yuqi},
  title   = {Pairwise {Frank-Wolfe} for Maximum Inscribed Balls: Enabling Real-Time Geometric Optimization},
  journal = {ICCK Transactions on Advanced Computing and Systems},
  year    = {2026},
  volume  = {2},
  number  = {1},
  pages   = {61--73},
  doi     = {10.62762/tacs.2025.318429}
}

@article{WangCai2025,
  author  = {Wang, Qing and Cai, Xizhen},
  title   = {A New Perspective on {U}-Statistic Variance Estimation},
  journal = {Stat},
  year    = {2025},
  volume  = {14},
  number  = {2},
  pages   = {e70070},
  doi     = {10.1002/sta4.70070}
}

@article{HonoreHu2018,
  author  = {Honor\'{e}, Bo E. and Hu, Luojia},
  title   = {Simpler Bootstrap Estimation of the Asymptotic Variance of {$U$}-Statistic-Based Estimators},
  journal = {The Econometrics Journal},
  year    = {2018},
  volume  = {21},
  number  = {1},
  pages   = {1--10},
  doi     = {10.1111/ectj.12099}
}

@article{KollerStahel2017,
  author  = {Koller, Manuel and Stahel, Werner A.},
  title   = {Nonsingular Subsampling for Regression {S} Estimators with Categorical Predictors},
  journal = {Computational Statistics},
  year    = {2017},
  volume  = {32},
  number  = {2},
  pages   = {631--646},
  doi     = {10.1007/s00180-016-0679-x}
}

@article{Hemani2011,
  author  = {Hemani, Gibran and Theocharidis, Athanasios and Wei, Wenhua and Haley, Chris},
  title   = {{EpiGPU}: Exhaustive Pairwise Epistasis Scans Parallelized on Consumer Level Graphics Cards},
  journal = {Bioinformatics},
  year    = {2011},
  volume  = {27},
  number  = {11},
  pages   = {1462--1465},
  doi     = {10.1093/bioinformatics/btr172}
}

@article{Wongseree2009,
  author  = {Wongseree, Waranyu and Assawamakin, Anunchai and Piroonratana, Theera and Sinsomros, Saravudh and Limwongse, Chanin and Chaiyaratana, Nachol},
  title   = {Detecting Purely Epistatic Multi-Locus Interactions by an Omnibus Permutation Test on Ensembles of Two-Locus Analyses},
  journal = {BMC Bioinformatics},
  year    = {2009},
  volume  = {10},
  number  = {1},
  pages   = {294},
  doi     = {10.1186/1471-2105-10-294}
}

@article{Winkler2016,
  author  = {Winkler, Anderson M. and Ridgway, Gerard R. and Douaud, Gwena\"{e}lle and Nichols, Thomas E. and Smith, Stephen M.},
  title   = {Faster Permutation Inference in Brain Imaging},
  journal = {NeuroImage},
  year    = {2016},
  volume  = {141},
  pages   = {502--516},
  doi     = {10.1016/j.neuroimage.2016.05.068}
}

@article{Hinrichs2015,
  author  = {Hinrichs, Chris and Ithapu, Vamsi K. and Sun, Qinyuan and Johnson, Sterling C. and Singh, Vikas},
  title   = {Speeding up Permutation Testing in Neuroimaging},
  journal = {arXiv preprint arXiv:1502.03536},
  year    = {2015},
  doi     = {10.48550/arXiv.1502.03536}
}

@article{Boysen2009,
  author  = {Boysen, Leif and Kempe, Angela and Liebscher, Volkmar and Munk, Axel and Wittich, Olaf},
  title   = {Consistencies and Rates of Convergence of Jump-Penalized Least Squares Estimators},
  journal = {The Annals of Statistics},
  year    = {2009},
  volume  = {37},
  number  = {1},
  pages   = {157--183},
  doi     = {10.1214/07-aos558}
}

\end{document}